\documentclass[acmsmall,screen]{acmart}

\usepackage{booktabs}
\usepackage{multirow}
\usepackage{graphicx}
\usepackage{subcaption}
\usepackage{xcolor}
\usepackage{listings}
\usepackage[ruled,vlined]{algorithm2e}
\usepackage{algorithmic}
\usepackage{balance}
\usepackage{colortbl}

\usepackage{xspace}

\newif\ifdraft
\drafttrue
\ifdraft
  \newcommand{\todo}[1]{\textcolor{red}{[TODO: #1]}}
  \newcommand{\note}[1]{\textcolor{blue}{[#1]}}
\else
  \newcommand{\todo}[1]{}
  \newcommand{\note}[1]{}
\fi

\newcommand{\rqfinding}[2]{%
  \par\nobreak\addvspace{5pt}\noindent
  \hbox to \linewidth{%
    \vrule width 1pt\hspace{5pt}%
    \parbox{\dimexpr\linewidth-6pt\relax}{\textbf{#1.} #2}}%
  \par\addvspace{4pt}}

\def\onlysection{}
\newcommand{\sect}[1]{%
  \def\thissection{#1}%
  \ifx\onlysection\empty \input{sections/#1}%
  \else\ifx\thissection\onlysection \input{sections/#1}\fi\fi}

\usepackage{pifont}
\usepackage{tcolorbox}
\usepackage{enumitem}
\usepackage{tabularx}
\usepackage{array}    % 用于 >{\raggedright...} 语法

\usepackage[normalem]{ulem}
\usepackage{color}

\usepackage{booktabs}
\def\BibTeX{{\rm B\kern-.05em{\sc i\kern-.025em b}\kern-.08em
    T\kern-.1667em\lower.7ex\hbox{E}\kern-.125emX}}

\newcommand{\BenchAudit}{\textsc{BenchAudit}}

\definecolor{auditBand}{gray}{0.952}
\definecolor{rqNarrower}{RGB}{220,240,226}
\definecolor{rqWider}{RGB}{250,226,224}
\definecolor{rqStable}{gray}{0.90}
\colorlet{rqFirst}{rqNarrower}
\colorlet{rqSecond}{rqStable}
\newcolumntype{Y}{>{\centering\arraybackslash}X}
\newcolumntype{K}[1]{>{\centering\arraybackslash}p{#1}}
\newcommand{\auditTable}[3][\small]{%
  #1\setlength{\tabcolsep}{#2}\renewcommand{\arraystretch}{#3}%
  \setlength{\aboverulesep}{1.6pt}\setlength{\belowrulesep}{1.8pt}}
\newcommand{\auditWTL}[3]{%
  \makebox[1.1em][c]{#1}/\makebox[1.1em][c]{#2}/\makebox[1.1em][c]{#3}}
\newcommand{\auditMean}[2]{%
  \makebox[2.25em][r]{#1}\,\makebox[1.85em][r]{(#2)}}

\begin{document}

\title[\BenchAudit{}: Auditing Construct Validity]{\BenchAudit{}: Auditing Construct Validity and Oracle Reliability in App-Generation Benchmarks}

\author{Xikai Yang}
\affiliation{%
  \institution{AMAP, Alibaba Group}
  \country{China}
}

\author{Xuan Liu}
\affiliation{%
  \institution{AMAP, Alibaba Group}
  \country{China}
}

\author{Dong Sun}
\affiliation{%
  \institution{AMAP, Alibaba Group}
  \country{China}
}

\author{Wenyang Wu}
\affiliation{%
  \institution{AMAP, Alibaba Group}
  \country{China}
}

\author{Hongbo Bi}
\affiliation{%
  \institution{AMAP, Alibaba Group}
  \country{China}
}

\author{Lingtao Kong}
\affiliation{%
  \institution{AMAP, Alibaba Group}
  \country{China}
}

\author{Jiawei He}
\affiliation{%
  \institution{AMAP, Alibaba Group}
  \country{China}
}

%% 双盲下 acmart 会自动隐藏作者信息，此处仍需填写以便终稿
% \author{Anonymous Author(s)}
% \affiliation{%
%   \institution{Anonymous Institution}
%   \country{}
% }

\begin{abstract}
Large language model (LLM) agents increasingly generate complete applications from natural-language requirements, and multi-dimensional benchmarks rank these agents by aggregating scores over success, quality, experience, stability, aesthetics, and backend completeness.
However, the actual measurement of each dimension is rarely verified: dimensions may compute unintended constructs, judges can be unreliable, and rankings often depend on aggregation rules, allowing internally consistent benchmarks to measure the wrong properties.
To address this limitation, we propose BenchAudit, a validity-audit protocol that treats the scoring pipeline itself as the object of study and explicitly separates construct alignment, judge reliability, and rule sensitivity.
BenchAudit reconstructs every scoring formula from source, audits construct alignment over the full production corpus with declared denominators, measures judge reliability by controlled re-scoring under byte-exact archived prompts, and recomputes agent rankings under ten aggregation rules, distilling the findings into a five-rule calibration protocol.
We evaluate BenchAudit on a production corpus of 2,120 platform entries from 172 workspaces and show that validity failures in app-generation benchmarks materially alter both metric meaning and agent ranking. 
Our audit finds that the success-rate metric collapses to a generation-and-launch gate on all 2,119 checkable entries, with 98.6\% of perfect-score entries still failing at least one business test case. We further find that oracle behavior is unstable across judging conditions: the aesthetics judge drops from ICC=0.98 under archived prompts to ICC=0.90 under released prompts, five judges select three different top-ranked agents on identical applications, and all seven manually verified undecidable assertions incorrectly pass. 
Finally, rankings reverse across aggregation rules, a result robust under bootstrap resampling. These findings show that benchmark validity must be established at the levels of construct, oracle, and aggregation, and that BenchAudit offers a practical audit-and-calibration protocol.
\end{abstract}

%% CCS 与关键词（提交前按 ACM CCS 工具生成替换）


\maketitle

\vspace{-4px}
\section{Introduction}
\label{sec:intro}
App-generation agents built on large language models (LLMs) can now produce complete, runnable applications from natural-language requirements \cite{yuan2025empowering,niemiec2026methodology}.
To compare these agents, recent benchmarks evaluate multiple dimensions, including success rate, quality, user experience, stability, aesthetics, and backend completeness, and then aggregate these scores into a system ranking \cite{wu2026looks,ortiz2025prompt,liu2026webcoderbench}. 
These rankings are often interpreted as evidence of relative agent capability and guide model selection. 
This reading is valid only if three conditions hold: each dimension must measure the construct it claims to measure, the judging pipeline must produce sufficiently reliable verdicts, and the final ranking must not depend materially on the chosen aggregation rule.

However, these assumptions are rarely examined explicitly, even though each can fail independently. 
A dimension may operationalize the wrong construct despite a reliable judge; a repeat-stable judge may deviate from its rubric or alter agent orderings when the model changes \cite{zheng2023judging}; and rankings may remain sensitive to aggregation rules even when dimensions are valid. This principle is well grounded in software-engineering measurement, which separates metrics from their intended constructs \cite{cronbach1955construct,mccabe1976complexity}, and it is increasingly important for modern benchmarks, where top scores can reflect the wrong target \cite{risse2025top,tandon2026re} and rigorous agentic evaluation requires explicit validity checks \cite{zhu2026establishing}.
In practice, these questions are usually conflated, and the gaps are specific: the mismatch between the construct a dimension name claims to measure and the quantity it actually computes \cite{jacobs2021measurement}.
These are not implementation bugs in the usual sense, but measurement failures: a benchmark can be internally consistent and still measure the wrong properties.

To address this problem, we introduce \BenchAudit{}, a validity-audit protocol for app-generation benchmarks that audits the scoring pipeline itself. 
\BenchAudit{} separates three questions that are often conflated: what each dimension actually measures, whether the judges are reliable, and whether the final ranking depends on the aggregation rule. 
It then distills the audit findings into a five-rule calibration protocol. 
Against prior benchmark analyses, \BenchAudit{} has two design choices: it reconstructs every scoring formula from source and recomputes every claim from primary records with declared denominators, and it evaluates construct, judge, and aggregation effects independently rather than collapsing them into a single quality judgment. 
This design elevates the evaluation instrument to a first-class subject of analysis without re-running agents: construct and sensitivity are audited by deterministic recomputation on archived evidence, while judge reliability is measured by controlled re-scoring of archived frames and screenshots.

We evaluate \BenchAudit{} on a production corpus of 2,120 platform entries, re-scoring aesthetics and assertion evidence under byte-exact prompts, and recomputing rankings on a 34-sample, five-agent paired cohort under ten aggregation rules to isolate instrument effects from agent behavior.
Our evaluation shows that \BenchAudit{} exposes benchmark failures that materially change how app-generation results should be interpreted. 
It reveals that the benchmark’s headline success metric does not reflect graded functional correctness, that judge behavior can alter verdicts and even the identity of the top-ranked agent, and that the reported winner can reverse under alternative aggregation rules. 
\BenchAudit{} also shows that these failures are actionable rather than merely diagnostic: its calibration rules correct denominators and separate missing measurement from measured zero on existing evidence, without re-running agents. 
Together, these results establish \BenchAudit{} as a practical way to turn benchmark auditing from an ad hoc sanity check into a reproducible basis for trustworthy capability comparisons.

Our main contributions are summarized as follows:
\begin{itemize}[leftmargin=*, itemsep=1pt, topsep=2pt, parsep=0pt]
\item We propose \BenchAudit{}, a validity-audit protocol that reconstructs every scoring formula from source and audits construct alignment over 2,120 platform entries, exposing a 2,119/2,119 identity and a 92.7\% divergence between the success-rate score and functional pass rate.
\item We design a judge-reliability protocol that re-scores archived esthetics frames and assertion evidence with repeat and cross-model calls under byte-exact prompts, to quantify within-model variance, cross-model agreement, and a default-true gap localized in truly undecidable assertions.
\item Through a 34-sample, five-agent study under ten aggregation rules, we demonstrate that agent rankings are rule-sensitive, with top-rank reversals remaining robust under bootstrap resampling, and separate agent change from instrument drift with a longitudinal control.
\item We distill the findings into a five-rule calibration protocol and reporting recommendations, and demonstrate on existing evidence how correcting the functional denominator and separating missing measurement from measured zero changes the published scores.
\end{itemize}

\vspace{-8px}
\section{Background and Related Work}
\label{sec:background}
\vspace{-4px}
\subsection{App-Generation Agents and Multi-Dimensional Benchmarks}
LLM agents now generate repository-level code and complete applications from natural-language requirements \cite{bairi2024codeplan,wang2025planning}. 
To compare these agents, benchmarks score binary resolve rates \cite{jimenez2023swe,yang2024swebenchmultimodal} or multi-dimensional rubrics over functionality, visual quality, and backend completeness \cite{liu2026webcoderbench,lu2026webgen,ran2025appforge}, and a parallel line of repository-level repair and improvement systems, including SWE-agent \cite{yang2024swe}, OpenHands \cite{wang2025openhands}, AutoCodeRover \cite{zhang2024autocoderover}, RepairAgent \cite{bouzenia2025repairagent}, Agentless \cite{xia2024agentless}, SWE-GPT \cite{ma2025swe}, and Lingxi \cite{yang2026lingxi}, orchestrates search, editing, and verification and is compared on acceptance rates and per-app cost. 
However, all of these evaluations treat the scoring pipeline as a trusted instrument: they report differences between agents without auditing what each dimension computes, so a construct gap in the instrument is indistinguishable from a capability difference between agents. 
\BenchAudit{} removes this blind spot by accepting the archived scores as given and auditing the instrument itself: it reconstructs every scoring formula from source and recomputes each dimension over the full production corpus, so that construct mismatches surface as measurable findings rather than invisible confounds in an agent comparison.

\vspace{-4px}
\subsection{LLM-as-Judge Reliability}
LLM judges exhibit position, verbosity, and self-preference biases \cite{zheng2023judging}. A recent survey reviews model-based evaluation of text and code \cite{naduacs2026large}.
Prior work documents judge biases, including position, verbosity, and self-preference, and calibrates judges against human labels or gold references \cite{wang2025can,chen2024mllm,gera2025justrank}. 
However, this work studies the judge in isolation on curated inputs, not the judge as embedded in a production scoring pipeline with un-pinned temperature and verbatim score extraction; it therefore cannot tell whether judge non-determinism actually propagates into a published ranking. 
\BenchAudit{} closes this gap by re-scoring the exact archived frames and screenshots under byte-exact archived prompts, measuring repeat and cross-model variance, and tracing that variance into the published score, so judge reliability becomes a measured property of the production pipeline rather than an assumed property of the model.

\vspace{-4px}
\subsection{Construct Validity and the Oracle Problem}
Even a perfectly reliable judge can measure the wrong quantity, and software-engineering measurement has long made this distinction: a metric is not its construct \cite{mccabe1976complexity,morales2015code,nagappan2005use}, a separation rooted in the classical theory of construct validity \cite{cronbach1955construct}. 
The oracle problem frames the same difficulty for testing, namely deciding whether observed behavior matches intended behavior \cite{barr2014oracle}, and repair research shows that a passing test is evidence rather than proof of correctness \cite{hoes2022cure}; flaky-test research \cite{luo2014empirical,bell2018deflaker}, search-based mobile testing \cite{mao2016sapienz}, and continuous-integration practice \cite{hilton2016usage} further show how environmental nondeterminism corrupts the runtime signals on which such verdicts rest. 
However, these lines offer concepts and diagnoses rather than an executable procedure: they do not tell a benchmark maintainer how to check, dimension by dimension, whether the computed quantity matches the advertised construct.
\BenchAudit{} operationalizes construct validity as exactly that procedure: an identity test against simpler recorded quantities and a divergence test against an independent proxy, each a recomputed count over a declared denominator, so that a construct gap is established by evidence rather than argued by analogy.

\vspace{-4px}
\subsection{Validity of Code-Generation and Agent Benchmarks}
Rigorous code-generation evaluation shows that weak test suites overstate correctness \cite{liu2023your}, and ConTested enforces consistency between generated code and its tests at the unit level \cite{dong2025contested}; benchmarking studies warn that a top score can reflect the wrong exam \cite{risse2025top}, that measurement must be re-evaluated, not assumed \cite{tandon2026re}, and that proxy metrics such as coverage and mutation scores need not correlate with effectiveness \cite{zhao2026coverage}, with execution-based uncertainty offering a complementary signal independent of a fixed proxy \cite{ren2026code}. 
For agent benchmarks, recent critiques argue that accuracy must be reported alongside cost \cite{kapoor2024ai} and that rigorous agentic benchmarks require explicit validity checks \cite{zhu2026establishing}. 
However, these checks stop at warnings, unit-level consistency, or single-axis proxies: none provides an enforceable, end-to-end audit for a multi-dimensional app-generation benchmark or tests whether the agent ranking depends on the aggregation rule. 
\BenchAudit{} fills this gap with a complete protocol: construct audit, judge-reliability measurement, and rule-sensitivity analysis on held-fixed evidence, closed by a five-rule calibration. It demonstrates that the ranking can reverse with the rule even when every score is held fixed.

\vspace{-4px}
\section{Motivated Example}
\label{sec:example}

A benchmark score is read as a statement about an agent, but three failures can break that reading: the score may compute a different quantity than its name advertises, the judge may pass an assertion its evidence cannot decide, and the winner may change with the aggregation rule. Fig.~\ref{fig:motivation} shows one instance of each, observed in a production app-generation benchmark. Each scenario is invisible to aggregate reporting, and together they define what a scoring-pipeline audit must check.

\vspace{-4px}
\subsection{Scenario 1: A Perfect Score, a Broken App}
Read the headline dimension, \emph{success rate}, at face value and the benchmark looks nearly perfect.
For instance, 1,906 corpus entries score 100 \emph{and} carry at least one business test case. Yet 1,879 of them (98.6\%) fail at least one business test case, and their mean business pass rate is only 43.3\%. 
The left panel of Fig.~\ref{fig:motivation} shows why the two readings diverge: of the dimension's sub-checks, only generated'' and launched'' are connected in source, while the issue-fix and requirement-extension sub-weights are never scored. 
The perfect score therefore certifies that the app was generated and launched , not that it works. 
Re-running agents cannot reveal this gap, because it lives in the instrument, not in the agents. 
The question this scenario raises is therefore not whether agents differ, but what the score actually computes: a dimension's name is a claim about its construct, and only reconstructing the scoring formula can verify that claim.

\vspace{-4px}
\subsection{Scenario 2: A Verdict the Evidence Cannot Support}
\begin{figure*}[t]
\centering
\includegraphics[width=0.88\textwidth]{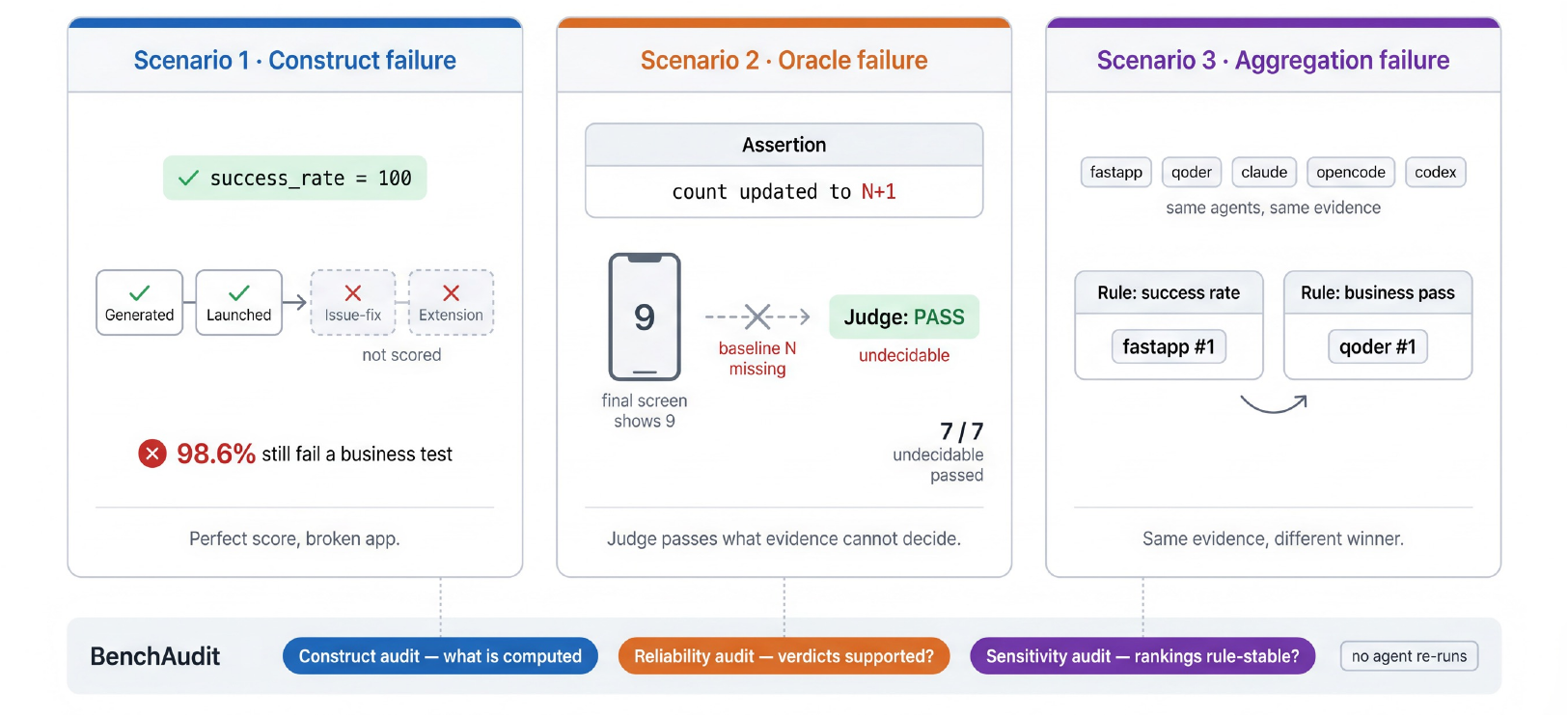}
\caption{Three failure modes of a multi-dimensional app-generation benchmark, one per audit axis. Left (construct): a success-rate score of 100 certifies only that the app was generated and launched, since the issue-fix and requirement-extension sub-checks go unscored; yet 98.6\% of perfect-score entries fail at least one business test. Middle (oracle): an ``updated to N+1'' assertion passes although the final screen shows only 9, with no baseline N; all 7 verified-undecidable assertions passed. Right (aggregation): on identical evidence from five agents, fastapp ranks first under success rate and qoder first under business test-case pass rate. Each failure is detectable from archived evidence alone, without re-running any agent.}
\label{fig:motivation}
\vspace{-8px}
\end{figure*}

The assertion judge receives one final screenshot and one assertion text. When the assertion is the quiz result page shows the correct count and the wrong count,'' the screen carries the evidence and the verdict is grounded. Test case TC023 of CraftBeerLog is different: the total tasting count has been synchronously updated to N+1.'' The baseline N existed only in an earlier action step; the final screen shows the number 9 and nothing else (middle panel of Fig.~\ref{fig:motivation}). Whether 9 equals N+1 is undecidable from this input : no model, however capable, can recover an unshown baseline from one screenshot . Yet the archived judge returned \emph{pass}.

This is not an isolated slip. Of the 2,017 archived assertions, 23 contain a cross-step or baseline referent marker (N+1, the remembered name,'' just now,'' ``the initial value''), and 20 of the 23 passed (87.0\%), against 1,524 of 1,994 (76.4\%) for assertions with no detected marker, a directional gap (Fisher one-sided p=0.18) consistent with a judge that, lacking decisive evidence, defaults to the question's intent and answers \emph{true}. The control class is defined by the absence of a detected marker, a proxy for decidability , not verified evidence sufficiency; a manual pixel-level audit of all 23 sharpens the picture: 15 are decidable static states the marker over-flags, 1 is a wrong-page capture, and 7 are genuinely undecidable cross-step baselines, all of which passed. Decidability is thus a property of the assertion together with the evidence supplied to the judge, not of the judge alone, and a pipeline that reports only aggregate pass rates cannot see it. The question this scenario raises is whether each verdict is supported by the evidence the judge actually received.

\vspace{-4px}
\subsection{Scenario 3: Same Evidence, a Different Winner}
Suppose every dimension computed its advertised construct and every judge were reliable. The conclusion could still depend on the scoring rule. On the 34-sample, five-agent paired cohort, all agents are scored on the same evidence, yet fastapp ranks first under success rate while qoder ranks first under business test-case pass rate (right panel of Fig.~\ref{fig:motivation}). The reversal is not a one-rule quirk: fastapp also leads under quality, aesthetics, and backend, but finishes last under experience (31.76 versus qoder's 90.58), because the web experience score is three-quarters generation latency. Bootstrap resampling quantifies the instability: the success-rate leader is sole top in only 49.1\% of draws, because the binary gate produces ties at 100 that resampling reshuffles. A selection decision that treats a single aggregate as a capability ordering is, on this cohort, a decision about the scoring rule. The question raised is whether a ranking survives a change of aggregation rule at all.

The three scenarios are independent: a benchmark can fail any one of them while passing the other two, and none is visible in aggregate reporting. All three, however, can be examined on archived evidence (recorded scores, prompts, screenshots, and test-case definitions) by deterministic recomputation or controlled re-scoring, without re-running any agent (bottom row of Fig.~\ref{fig:motivation}). An audit of the instrument itself is therefore practical, and these three questions it must answer.

\vspace{-4px}
\section{Study Design}
\label{sec:study}
This study examines what a multi-dimensional app-generation benchmark actually measures and whether its rankings are robust to changes in judge model or aggregation rule. 
The three audit axes are kept separate so that each finding is attributable to a specific mechanism: a dimension may compute the wrong construct while its judge remains reliable, and a ranking may be rule-sensitive while every dimension is valid.

\vspace{-4px}
\subsection{Study Overview and Research Questions}
\label{sec:rqs}
\begin{figure*}[t]
\centering
\includegraphics[width=0.9\textwidth]{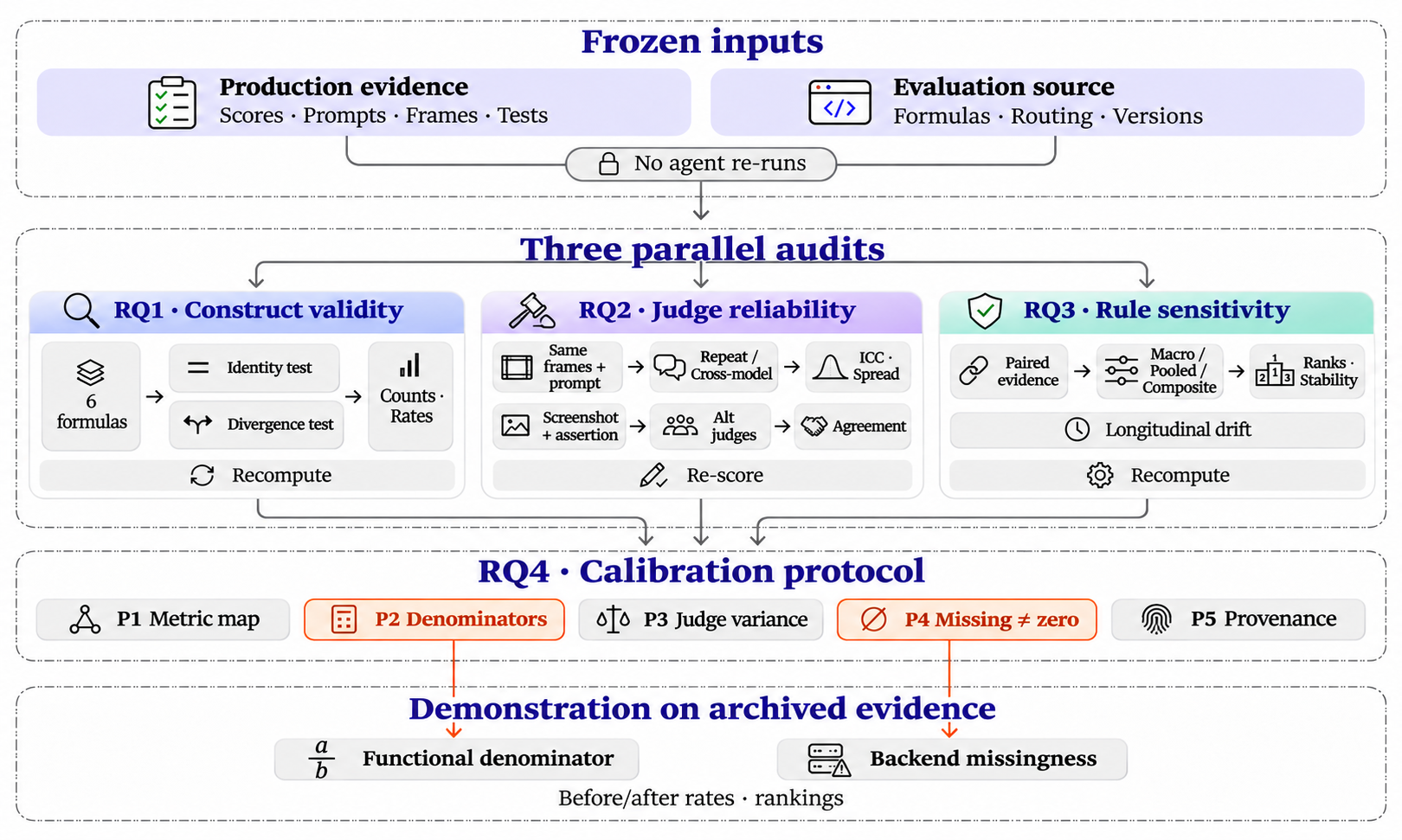}
\caption{The \BenchAudit{} workflow. Frozen production evidence and evaluation source (no agent re-runs) feed three parallel audits---construct validity (RQ1), judge reliability (RQ2), and rule sensitivity (RQ3)---whose findings are distilled into the calibration protocol P1--P5. The bottom band is the RQ4 demonstration: P2 repairs the functional denominator and P4 treats missing backend capture as missing, and before/after rates and rankings are recomputed on the archived evidence.}
\label{fig:1}
\vspace{-16px}
\end{figure*}

The audit spans the full production corpus of the benchmark (Fig.~\ref{fig:corpus}), five studied agents, and five judge models, and addresses four research questions (RQs):
\begin{itemize}[leftmargin=*, itemsep=1pt, topsep=2pt, parsep=0pt]
\item \textbf{RQ1 (Construct validity):} What does each scored dimension actually compute, and does it measure its advertised construct?
\item \textbf{RQ2 (Judge reliability):} How reliable are the VLM judges on identical archived evidence, as measured by within-model repeat variance and cross-model agreement?
\item \textbf{RQ3 (Rule sensitivity):} How sensitive are agent rankings to the aggregation rule, cross-sectionally and longitudinally?
\item \textbf{RQ4 (Calibration):} Can a minimal calibration protocol remove the identified pollutants, and how much does the ranking change?
\end{itemize}
Fig.~\ref{fig:1} shows the workflow: frozen inputs feed three parallel audits, one per RQ1--RQ3, whose findings are distilled into a five-rule calibration protocol (P1--P5, RQ4); two of the five rules are then demonstrated on the same archived evidence.

\vspace{-4px}
\subsection{Benchmark and Audit Corpus}
\label{sec:dataset}
\begin{figure*}[t]
\centering
\includegraphics[width=\textwidth]{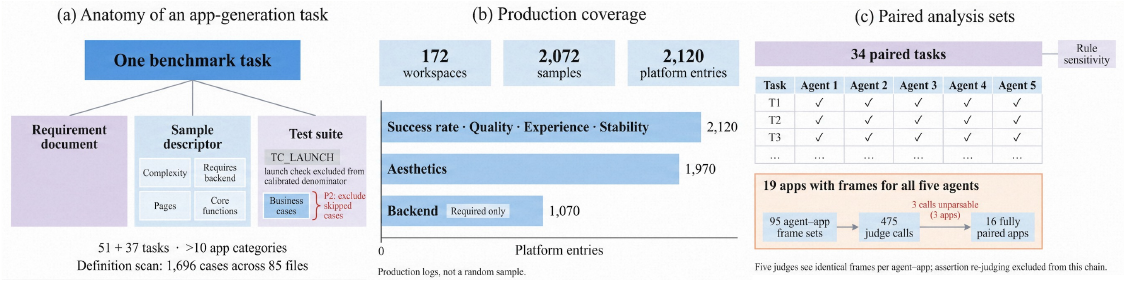}
\caption{Audit corpus and paired analysis sets. (a) Anatomy of one benchmark task: requirement document, sample descriptor, and test suite, with the launch check excluded from the calibrated functional denominator and skipped cases excluded under P2. (b) Production coverage per dimension; the log is not a random sample. (c) Paired sets: 34 five-agent tasks (V2, evaluation 0.2.0) for rule sensitivity, and the 19-app frame chain---95 agent--app frame sets, 475 judge calls, three unparseable calls excluded---yielding 16 fully paired apps; all five judges see identical frames per agent--app.}
\label{fig:corpus}
\vspace{-14px}
\end{figure*}

Fig.~\ref{fig:corpus}(a) decomposes one benchmark task into a requirement document, a sample descriptor (complexity, requires\_backend, pages, core functions), and a test suite; the suite's launch check is excluded from the calibrated functional denominator, and skipped cases are excluded under P2. The dataset comprises two versions (V1: 51 samples; V2: 37) across more than ten application categories, and the audited definition scan covers 1,696 test-case definitions across 85 files.

The production log (Fig.~\ref{fig:corpus}(b))
contains 2,120 entries (172 workspaces, 2,072 samples) with complete coverage on success\_rate, quality, experience, and stability; aesthetics covers 1,970 entries and backend the 1,070 requiring one.  
The log is not a random sample: fastapp contributes 1,796 samples and the web platform is over-represented.  We report this bias rather than correcting it.

Two paired analysis sets support the downstream audits (Fig.~\ref{fig:corpus}(c)).  
The rule-sensitivity set comprises 34 samples evaluated by all five agents in contemporaneous August-2026 workspaces (V2, evaluation 0.2.0). 
The paired aesthetics set re-scores 19 cohort apps with all five judges: 95 agent--app frame sets yield 475 calls, three unparseable calls are excluded, leaving 16 fully paired apps.  
Pairing on app removes the difficulty confound of an unpaired sweep; because the cohort is difficulty-enriched and $n=34$ limits power, comparisons are descriptive.

\vspace{-4px}
\subsection{Studied Agents, Judge Models, and Comparisons}
\label{sec:compared}
The audited agents are fastapp, claude, codex, opencode, and qoder; the judge models are qwen3.6-plus (the archived production judge), qwen3.7-plus, qwen3.8-flash, qwen3.8-max, and deepseek-v4.1-flash-1017, via an OpenAI-compatible gateway. 
Each axis fixes its own comparison (Fig.~\ref{fig:1}, middle band). 
The construct audit tests each dimension's computed quantity against an independent proxy for its advertised construct, via identity and divergence tests. 
The judge experiment re-scores identical evidence with the original model, using repeats to isolate within-model variance, and with alternative models (four for aesthetics, three for assertions) to isolate model choice; its paired variant compares agent orderings under each judge on identical apps.
The rule study replays aggregation rules on the same entries, so any ranking change is attributable to the rule not the agents. 
The calibration demonstration compares rankings before and after applying P2 and P4.

\emph{\textbf{Frozen instruments and call configuration.}}\phantomsection\label{sec:impl} The evaluation source is frozen at an internal revision and cross-checked against the public release; the platform-routing logic is identical in both. The aesthetics prompt is rule version 1.0; the assertion prompt is reproduced byte-exactly from the bundled open-source UI-automation core. The aesthetics payload carries model and messages only, replicating the production scorer; the assertion judge runs at temperature 0 in source, and the assertion re-judge payload sets temperature 0 to match, isolating model choice. Concurrency is probed before scaling, following the observation that four-way concurrency triggers provider rate limits. Each call record stores requested and echoed model, usage, latency, raw output, parsed result, and input hashes; credentials are kept in a temporary file and never persisted to any record.

\vspace{-4px}
\subsection{Audit Procedure}
\label{sec:procedure}
Evidence and instrument versions are frozen before any call, and each audit is linked to its entry, instrument version, and artifact. The procedure follows the three axes of Fig.~\ref{fig:1}, then calibrates.

\textbf{(1) Reconstruct formulas and audit constructs.}\phantomsection\label{sec:construct}
Let a benchmark entry be a pair (a, s) of agent a and sample s, with dimension-score vector d(a, s) = (success\_rate, quality, experience, stability, aesthetics, backend). 
Each dimension is implemented by a scoring formula $f_d$; the \emph{advertised construct} $c_d$ is what the dimension claims to measure, and the \emph{computed quantity} $q_d$ is what $f_d$ returns on the archived evidence.  We reconstruct every $f_d$ from the frozen source, recording file and line for each weight, gate, and deduction, and verify the reconstruction against the public release of the benchmark so the audited mechanism is not an artifact of a private fork.

The reconstruction exposes a name--computation gap in every dimension. \emph{success\_rate} advertises the fraction of requirements implemented but computes 0.6\textperiodcentered{}generation + 0.2\textperiodcentered{}issue-fix + 0.2\textperiodcentered{}extension, where the issue-fix and extension sub-weights are (``dead''), leaving a renormalized binary generation-and-launch. \emph{quality} advertises functional correctness but computes a pass-rate base minus linear stability (weight 0.2) and backend (weight 0.3) deductions, with a dead static-code sub-weight. \emph{experience} advertises user experience but computes, on the web platform, 0.75\textperiodcentered{}duration + 0.25\textperiodcentered{}aesthetics after dropping the package weight and renormalizing. \emph{stability} advertises runtime robustness and computes 1 $-$ (crash + ANR + white-screen)/runs, yet the web platform lacks the crash/ANR channel. \emph{aesthetics} is a single VLM call over mean-hash-deduped frames with no temperature or seed, its overall taken verbatim from the response. \emph{backend} captures only when required, scores the mean request pass-rate, sets the pass flag on any success, and maps missing capture to 0. Each gap becomes one audit question: does the gate track the functional pass rate, where does the functional signal live, is experience dominated by latency, does the stability channel exist per platform, is the judge reliable, and does a backend zero mean incapability or no capture?

\emph{\textbf{Construct alignment.}} Dimension d is construct-aligned on entry (a, s) when q\_d equals the value c\_d would take on that entry, within a declared tolerance. Because c\_d is often not directly recorded, we audit alignment by two recomputable tests: an \emph{identity test}, checking whether q\_d reduces to a simpler recorded quantity (e.g., the generation-and-launch composite), and a \emph{divergence test}, checking whether q\_d disagrees with an independent proxy for c\_d. Each test reports a numerator and a denominator over the entries where the comparison is defined.

We make the divergence test concrete with the functional pass rate as the independent proxy for functional correctness.  For an entry $e$, let $B(e)$ be its business test cases, i.e.\ the test suite of Fig.~\ref{fig:corpus}(a) minus the launch check.  The proxy $P(e)$ and the construct-divergence rate $D$ of the success-rate dimension $s$ against this proxy are: 
\begin{equation}
P(e) = \frac{1}{|B(e)|} \sum_{t \in B(e)} \mathbb{1}[\mathrm{pass}(t)] \times 100, \qquad D = \frac{1}{|E|} \sum_{e \in E} \mathbb{1}\bigl[\, |s(e) - P(e)| > \tau \,\bigr],
\end{equation}
where $P(e)$ is the fraction of business test cases that pass on a 0--100 scale, $\tau = 0.5$ percentage points, and $E$ the entries where both $s(e)$ and $P(e)$ are defined.  Two limitations are intrinsic: $P$ is a proxy, so divergence flags construct misalignment rather than adjudicating which quantity is wrong; and entries with an absent field are excluded from $E$, counted, never imputed.  
The identity test is the analogous indicator with tolerance $0.01$ against the generation-and-launch composite.

\textbf{(2) Re-score judges under controlled replay.}\phantomsection\label{sec:judge}
The benchmark uses VLM judges in two places (Fig.~\ref{fig:1}, RQ2 column): the aesthetics scorer, a single call over a deduplicated frame set, and the assertion judge, a call over the final screenshot and the assertion text. Re-scoring reproduces the exact archived prompt and payload, so any observed variance reflects the production configuration rather than a perturbed one.

\emph{\textbf{Aesthetics repeat and cross-model re-scoring.}} Holding the frame set and the rule-version prompt fixed, we re-issue the scoring call $k$ times with the original judge model and once with each alternative model, and report the within-model range and standard deviation, the cross-model spread on identical frames, and a consistency check of the verbatim overall against the rubric-weighted sub-dimension sum. Repeat reliability is quantified by the one-way random-effects intraclass correlation on per-sample repeat groups, and consistency by the discrepancy rate between the verbatim overall and the rubric-weighted sub-dimension sum:
\begin{equation}
\mathrm{ICC}(1,1) = \frac{\mathrm{MS}_B - \mathrm{MS}_W} {\mathrm{MS}_B + (n_0 - 1)\,\mathrm{MS}_W}, \qquad \Delta = \frac{1}{|C|} \sum_{c \in C} \mathbb{1}\bigl[\, |o(c) - \textstyle\sum_i w_i\, s_i(c)| > \tau \,\bigr],
\end{equation}
where $\mathrm{MS}_B$ is the between-sample mean square, $\mathrm{MS}_W$ the within-sample (repeat) mean square, $n_0$ an effective repeat count correcting for unbalanced group sizes, $C$ the set of calls, $\tau = 0.5$, $w_i$ the rule-1.0 rubric weights, and $s_i$ the five sub-dimension scores.  A high ICC certifies repeat stability only, not that the aesthetics score measures visual quality. The reference sum is rule-version-dependent: a different prompt version changes the weights and hence the discrepancy.

\emph{\textbf{Assertion re-judging.}} From the embedded execution report we extract the exact assertion text, the final screenshot, the archived verdict, and the judge model, then re-issue the assertion call with the original and alternative models using the byte-exact judging prompt. We stratify assertions into a referent class---assertions whose evidence depends on an earlier action step or a baseline value not shown in the final screenshot---and a decidable control class, and measure agreement with the archived verdict, cross-model agreement, and the direction of disagreement.

\emph{\textbf{Termination discipline.}} Every call is classified as a model outcome or an environment termination (rate limit, timeout, connection error). Environment terminations are retried and never counted as model failures; a provider rejection of repetitive tool use is counted as a model outcome.

\textbf{(3) Replay aggregation rules and calibrate.}\phantomsection\label{sec:rule} Holding the archived evidence fixed, we recompute rankings under a declared set of aggregation rules (Fig.~\ref{fig:1}, RQ3 column).  Let $x_r(a,s)$ be the per-sample quantity defined by rule $r$ for agent $a$ on sample $s$, and $S(a)$ the samples of agent $a$.  A \emph{macro} rule averages samples with equal weight, whereas a \emph{pooled} rule weights by test cases:
\begin{equation}
M_r(a) = \frac{1}{|S(a)|} \sum_{s \in S(a)} x_r(a,s), \qquad T(a) = \frac{\sum_{s \in S(a)} \sum_{t \in B(a,s)} \mathbb{1}[\mathrm{pass}(t)]}{\sum_{s \in S(a)} |B(a,s)|} \times 100,
\end{equation}
with $B(a,s)$ the business test cases of the entry (the launch-inclusive variant adds the launch check to every $B$).  The equal-weight composite rescales success\_rate, quality, experience, and aesthetics to 0--100, averages them per sample, and macro-averages over samples.  
A ranking is \emph{rule-sensitive} when the identity of the top agent, or the sign of a pairwise difference, changes across rules.

\emph{\textbf{Longitudinal control.}} For samples evaluated in more than one workspace over time, we record the evaluation version, dataset version, and aesthetics rule version alongside the scores, and flag series in which the test-case denominator changes mid-series: such series cannot be read as agent progress without controlling for instrument drift.

\emph{\textbf{Calibration protocol.}} The findings distill into five rules (Fig.~\ref{fig:1}, bottom band): (P1) publish a construct-to-metric map and name dimensions after what they compute; (P2) declare the denominator of every rate and exclude launch checks and skipped cases from functional pass rates; (P3) pin judge temperature and seed, or report repeat-measurement variance; (P4) distinguish a missing measurement from a measured zero; and (P5) bind every verdict to the evidence bytes and the instrument version that produced it.

\vspace{-4px}
\subsection{Outcome Measures}
\label{sec:metrics}
Each RQ is answered with its own family of measures, recomputed from primary records over declared denominators.

\emph{\textbf{Construct audit (RQ1).}} We report the identity count and the divergence rate D; the distribution of success\_rate; and the \emph{false-success base rate}
\begin{equation}
F = \frac{|\{e : s(e) = 100 \wedge P(e) < 100\}|}{|\{e : s(e) = 100 \wedge P(e)\ \mathrm{defined}\}|},
\end{equation}
reported with a Wilson 95\% score interval, together with per-platform breakdowns and entry-level Spearman rank correlations $\rho$ between each dimension and the business pass rate.

\emph{\textbf{Judge reliability (RQ2).}} We report the within-model range and pooled standard deviation, ICC(1,1) with a 95\% confidence interval, the cross-model per-entry standard deviation and max--min spread, the discrepancy rate $\Delta$, the agent ordering under each judge with top-two gaps and standard errors, mean pairwise Kendall $\tau$ between judge orderings, verdict agreement rates with Cohen's $\kappa$ (same-model re-judge versus archive) and Fleiss' $\kappa$ (four-model panel), and bootstrap leader-selection frequencies. For the assertion default-true gap we report a manual pixel-level decidability audit of every marker-flagged referent assertion, with Fisher exact one-sided tests (Holm-corrected across the three comparisons) and exact binomial bounds; at the observed sample sizes these comparisons are directional, so we report direction and exact bounds rather than significance.

\emph{\textbf{Rule sensitivity (RQ3).}} We report per-rule agent scores and ranks, pairwise win/tie/loss counts with pooled and median sample-level differences in percentage points, and \emph{\textbf{bootstrap rank stability}}---resampling the paired samples with replacement (B = 10,000, seed 20261127), recomputing every rule on each draw, and recording each leader's probability of sole top rank,
\begin{equation}
\Pr(\mathrm{sole\ top}) = \frac{1}{B} \sum_{b=1}^{B} \mathbb{1}\bigl[\mathrm{rank}_b(a) = 1 \wedge \text{unique}\bigr],
\end{equation}
with 2.5--97.5 percentile rank intervals (average ranks for ties).

\emph{\textbf{Calibration (RQ4).}} We report before/after pooled rates and zero rates over the retained denominators, with a naive-versus-precise contrast for the missing-measurement rule.

\vspace{-4px}
\subsection{Analysis Procedure}
\label{sec:analysis}
The analysis unit differs by axis: the construct audit counts platform entries; the paired cross-judge experiment compares judge orderings on identical apps; and the rule-sensitivity study compares aggregation rules on the same 34 paired samples. Bootstrap resampling draws paired samples with replacement and recomputes every rule on each draw, keeping all comparisons paired. Because the cohort is small and paired, win/tie/loss counts and median sample-level differences are treated as descriptive of this cohort and are not extrapolated to a population. Entries where a required field is absent are excluded and counted, never imputed; the audit scripts are deterministic, and no number is quoted from a summary without recomputation from the retained per-entry records.

% \vspace{-4px}
\section{Result}

% \vspace{-4px}
\subsection{RQ1: Construct validity}
\label{sec:rq1}

\noindent\textbf{Motivation.} A generated app can launch successfully while failing to implement requested features. RQ1 examines what each of the six dimensions measures by tracing its scoring logic and comparing recorded scores with business test outcomes.

\noindent\textbf{Results.} The success score measures generation and launch rather than functional correctness. The evaluator assigns no active weight to issue fixes or requirement extensions, renormalizing the remaining weights into a binary gate. This generation-and-launch score matched \texttt{success\_rate} on all 2,119 checkable entries within 0.01 points. Of the 2,120 recorded scores, 1,936 were 100, 183 were zero, and one was intermediate.

Conditioning on a perfect score (excluding 30 entries without business tests), 1,879 of the remaining 1,906 entries failed at least one business test (98.6\%, Wilson 95\% CI 97.9--99.0\%). Among these, 114 passed no business tests and 965 passed fewer than half; conversely, none of the 120 zero-score entries with a defined rate passed half the tests. Overall, among 2,027 entries with a defined business pass rate, 1,880 (92.7\%) differed from the success score by more than 0.5 percentage points (pp). Figure~\ref{fig:2} plots the two endpoints.

On the paired cohort, the business pass rate correlated most strongly with quality (Spearman $\rho=0.96$, $n=169$), followed by success ($0.56$), stability ($0.43$), aesthetics ($0.28$, $n=153$), and experience ($0.27$). This follows directly from the scoring formula: for base test score $T$, stability $S$, and backend score $B$ (0--100 scale), quality is $Q=T-0.2T(1-S/100)-0.3T(1-B/100)$, with static code analysis contributing nothing. At the agent level, success and business pass rates yield similar rankings ($\rho=0.80$ across five agents), despite weak guarantees for individual apps.

The remaining dimensions exhibit analogous construct gaps. On the web path, generation duration accounts for 75\% of experience and aesthetics for 25\%. Stability records white screens but lacks crash or ANR signals, a limitation extending to miniprograms via web preview. Of 1,970 aesthetics scores (single visual judgments), 43 were zero (41 coinciding with zero success). Likewise, 339 of 378 backend zeros among 1,070 required entries had no captured requests, conflating missing measurements with failures. RQ4 examines how these missing traces affect comparisons.

\rqfinding{Construct Validity}{Overall, across all six audited dimensions, every scoring formula exhibits a measurable gap between its advertised construct and its actual computation. Most critically, the headline success-rate metric collapses identically into a binary generation-and-launch gate on all 2,119 checkable entries, yielding a 98.6\% false-success rate where perfect-scoring entries still fail business test cases.}

\par\addvspace{4px}
\noindent
\begin{minipage}[t]{.49\linewidth}
\vspace{0pt}
\centering
\captionsetup{type=figure}
\includegraphics[width=0.88\linewidth]{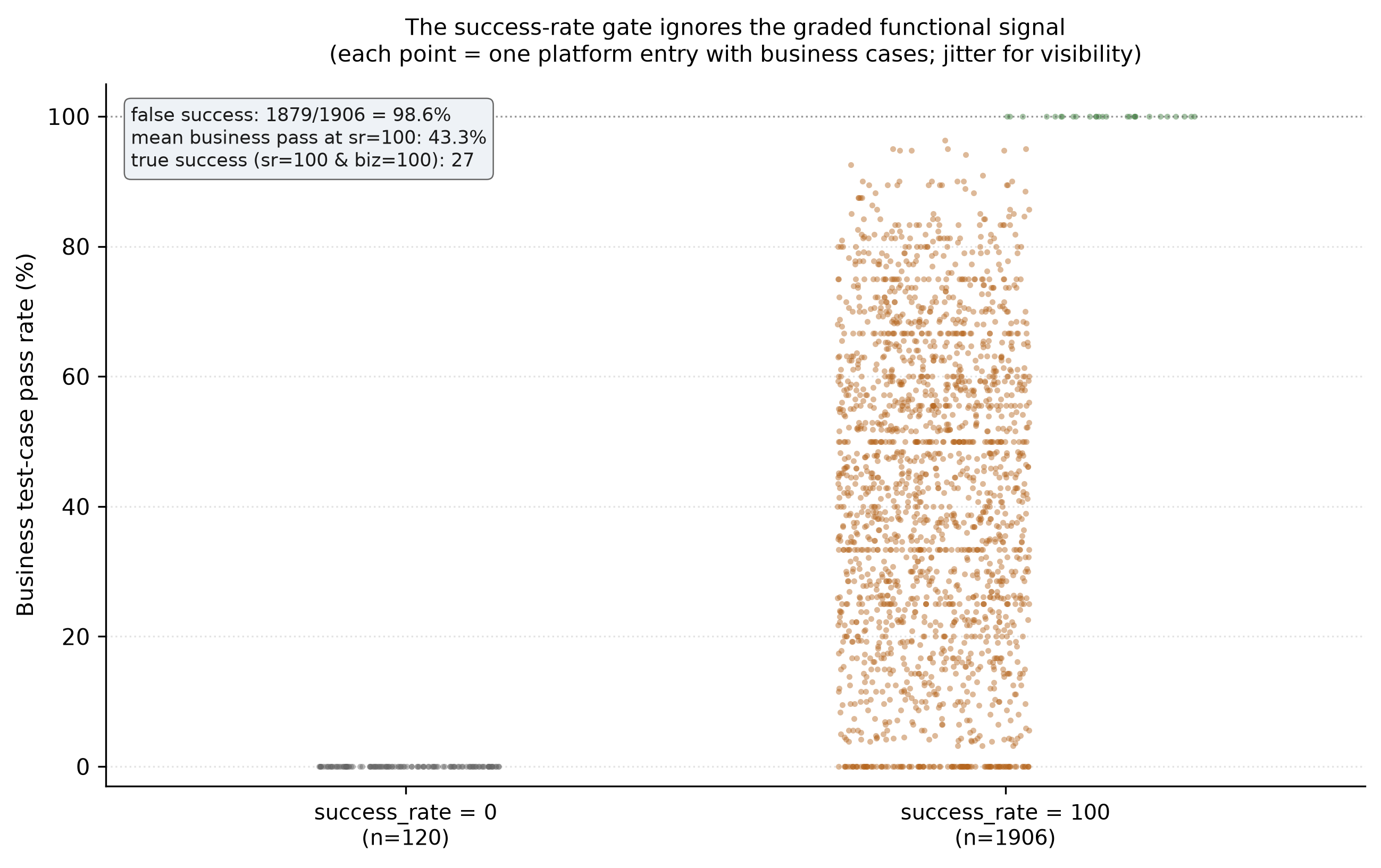}
\caption{Business test pass rates for entries scoring 0 or 100 on
success. Among 1,906 entries scoring 100, only 27 passed every test
(green).}
\label{fig:2}
\end{minipage}\hfill
\begin{minipage}[t]{.49\linewidth}
\vspace{0pt}
\centering
\captionsetup{type=table}
\caption{Repeatability of three qwen3.6-plus aesthetics scores per entry (0--10). Pooled SD doubled on the 15 shared entries.}
\label{tab:4}
\auditTable{3pt}{1.15}
\begin{tabularx}{\linewidth}{lYY}
\toprule
\textbf{Statistic} & \textbf{Archived} & \textbf{Released} \\
\midrule
Pooled SD & 0.43 & 0.77 \\
ICC(1,1) & 0.98 & 0.90 \\
\quad 95\% CI & [0.95, 0.99] & [0.72, 0.96] \\
Mean range & 0.73 & 1.06 \\
Max. range & 1.60 & 3.50 \\
\rowcolor{auditBand}
SD (shared 15) & 0.43 & 0.87 \\
\bottomrule
\end{tabularx}

\end{minipage}
\par\addvspace{2px}

\vspace{-4px}
\subsection{RQ2: Judge reliability}
\label{sec:rq2}

\noindent\textbf{Motivation.} A single visual judgment can affect both an app's score and an agent's rank. RQ2 separates variation across repeated calls from disagreement across judges by replaying identical archived frames for aesthetics and identical screenshots and prompts for assertions.

\noindent\textbf{Results.} Repeated aesthetics scores were consistent within each session, yet five judges selected three different leaders on the same 16 apps. The production model reproduced most archived assertion verdicts, while agreement across models was moderate.

% RQ2. Replaces the within-judge repeat plot.
% Preamble: \usepackage{booktabs,xcolor,colortbl}
\begin{table*}[!htbp]
\caption{RQ2. Variation in qwen3.6-plus aesthetics scores across three runs. Panel A compares the same 15 agent--app pairs across sessions. Panel B reports the 15 additional pairs in the released session.}
\label{tab:rq2-repeat}
\centering
\auditTable{3.4pt}{1.03}
% Keep Agent and App at the same positions in both panels.
\begin{tabularx}{\linewidth}{l p{76pt} Y K{27pt} K{14pt} Y K{27pt} K{14pt} K{18pt}}
\toprule
\multicolumn{9}{l}{\textbf{A. Agent--app pairs scored in both sessions} ($n=15$)} \\
\addlinespace[2.5pt]
 & & \multicolumn{3}{c}{\textbf{Archived prompt}} & \multicolumn{3}{c}{\textbf{Released HEAD prompt}} & \\
\cmidrule(lr){3-5}\cmidrule(lr){6-8}
\textbf{Agent} & \textbf{App} & \textbf{[Min, Max]} & \textbf{Mean} & $\mathbf{R}$ & \textbf{[Min, Max]} & \textbf{Mean} & $\mathbf{R}$ & $\mathbf{\Delta R}$ \\
\midrule
& AncientScript & [8.5, 8.9] & 8.70 & 0.4 & [4.8, 8.3] & 6.97 & \textbf{3.5} & \cellcolor{rqWider}$+3.1$ \\
& AquariumManager & [7.6, 8.2] & 7.87 & 0.6 & [7.6, 9.0] & 8.47 & 1.4 & \cellcolor{rqWider}$+0.8$ \\
\multirow{-3}{*}{\textbf{fastapp}} & BirdWatching & [6.7, 7.2] & 6.93 & 0.5 & [4.5, 7.8] & 6.60 & 3.3 & \cellcolor{rqWider}$+2.8$ \\
\rowcolor{auditBand}
& AncientScript & [8.7, 9.1] & 8.90 & 0.4 & [8.2, 8.6] & 8.37 & 0.4 & \cellcolor{rqStable}\phantom{$+$}0.0 \\
\rowcolor{auditBand}
& AquariumManager & [0.0, 0.5] & 0.17 & 0.5 & [0.0, 0.0] & 0.00 & 0.0 & \cellcolor{rqNarrower}$-0.5$ \\
\rowcolor{auditBand}
\multirow{-3}{*}{\textbf{claude}} & BirdWatching & [1.9, 3.5] & 2.60 & \textbf{1.6} & [2.0, 2.7] & 2.40 & 0.7 & \cellcolor{rqNarrower}$-0.9$ \\
& AncientScript & [7.9, 8.6] & 8.20 & 0.7 & [7.8, 8.1] & 7.90 & 0.3 & \cellcolor{rqNarrower}$-0.4$ \\
& BirdWatching & [0.5, 1.0] & 0.67 & 0.5 & [0.0, 0.5] & 0.17 & 0.5 & \cellcolor{rqStable}\phantom{$+$}0.0 \\
\multirow{-3}{*}{\textbf{codex}} & BudgetTracker & [2.9, 3.8] & 3.40 & 0.9 & [3.9, 4.4] & 4.10 & 0.5 & \cellcolor{rqNarrower}$-0.4$ \\
\rowcolor{auditBand}
& AncientScript & [7.7, 8.5] & 7.97 & 0.8 & [7.1, 8.9] & 8.17 & 1.8 & \cellcolor{rqWider}$+1.0$ \\
\rowcolor{auditBand}
& AquariumManager & [6.1, 6.8] & 6.53 & 0.7 & [4.7, 7.2] & 6.00 & 2.5 & \cellcolor{rqWider}$+1.8$ \\
\rowcolor{auditBand}
\multirow{-3}{*}{\textbf{opencode}} & BudgetTracker & [6.1, 7.0] & 6.63 & 0.9 & [5.9, 7.1] & 6.47 & 1.2 & \cellcolor{rqWider}$+0.3$ \\
& AncientScript & [6.3, 7.8] & 7.20 & 1.5 & [6.5, 7.8] & 7.13 & 1.3 & \cellcolor{rqNarrower}$-0.2$ \\
& AquariumManager & [7.6, 7.7] & 7.67 & 0.1 & [7.7, 8.1] & 7.87 & 0.4 & \cellcolor{rqWider}$+0.3$ \\
\multirow{-3}{*}{\textbf{qoder}} & BirdWatching & [6.5, 7.3] & 7.00 & 0.8 & [7.2, 7.8] & 7.43 & 0.6 & \cellcolor{rqNarrower}$-0.2$ \\
\midrule
\end{tabularx}\par
\nointerlineskip
\begin{tabularx}{\linewidth}{l p{76pt} YYY K{62pt} K{31pt} K{19pt}}
\multicolumn{8}{l}{\textbf{B. Agent--app pairs added in the released HEAD session} ($n=15$)} \\
\addlinespace[2.5pt]
 & & \multicolumn{3}{c}{\textbf{Individual scores}} & \multicolumn{3}{c}{\textbf{Released HEAD prompt}} \\
\cmidrule(lr){3-5}\cmidrule(lr){6-8}
\textbf{Agent} & \textbf{App} & \textbf{Run 1} & \textbf{Run 2} & \textbf{Run 3} & \textbf{[Min, Max]} & \textbf{Mean} & $\mathbf{R}$ \\
\midrule
& BudgetTracker & 6.6 & 7.8 & 5.5 & [5.5, 7.8] & 6.63 & 2.3 \\
& CoffeeGuide & 9.2 & 9.2 & 9.3 & [9.2, 9.3] & 9.23 & 0.1 \\
\multirow{-3}{*}{\textbf{fastapp}} & CoffeeRoastLog & 8.2 & 8.9 & 8.8 & [8.2, 8.9] & 8.63 & 0.7 \\
\rowcolor{auditBand}
& BudgetTracker & 4.5 & 4.5 & 4.5 & [4.5, 4.5] & 4.50 & 0.0 \\
\rowcolor{auditBand}
& CoffeeGuide & 4.2 & 3.8 & 3.5 & [3.5, 4.2] & 3.83 & 0.7 \\
\rowcolor{auditBand}
\multirow{-3}{*}{\textbf{claude}} & CoffeeRoastLog & 6.6 & 7.3 & 6.8 & [6.6, 7.3] & 6.90 & 0.7 \\
& CoffeeGuide & 7.2 & 7.5 & 6.8 & [6.8, 7.5] & 7.17 & 0.7 \\
& CoffeeRoastLog & 4.8 & 6.0 & 5.8 & [4.8, 6.0] & 5.53 & 1.2 \\
\multirow{-3}{*}{\textbf{codex}} & HappyMatch & 3.5 & 5.1 & 4.5 & [3.5, 5.1] & 4.37 & 1.6 \\
\rowcolor{auditBand}
& CoffeeGuide & 5.0 & 4.5 & 4.8 & [4.5, 5.0] & 4.77 & 0.5 \\
\rowcolor{auditBand}
& CoffeeRoastLog & 7.7 & 7.4 & 7.5 & [7.4, 7.7] & 7.53 & 0.3 \\
\rowcolor{auditBand}
\multirow{-3}{*}{\textbf{opencode}} & FlashSale & 7.0 & 7.4 & 7.2 & [7.0, 7.4] & 7.20 & 0.4 \\
& BudgetTracker & 4.8 & 7.5 & 8.1 & [4.8, 8.1] & 6.80 & 3.3 \\
& CoffeeGuide & 5.2 & 4.5 & 4.5 & [4.5, 5.2] & 4.73 & 0.7 \\
\multirow{-3}{*}{\textbf{qoder}} & CoffeeRoastLog & 7.3 & 7.2 & 7.2 & [7.2, 7.3] & 7.23 & 0.1 \\
\bottomrule
\end{tabularx}\par
\smallskip
\begin{minipage}{\linewidth}
\small
\emph{Note.} For each pair, $R$ is the maximum minus the minimum of three scores (0--10) on the same frames. Bold marks each session's widest range. For $\Delta R=R_{\mathrm{released}}-R_{\mathrm{archived}}$, green indicates a narrower range, red a wider range and gray no change. 
\end{minipage}
\vspace{-12px}
\end{table*}

Calling qwen3.6-plus three times per entry under production settings, Table~\ref{tab:4} summarizes the 0--10 scores for the archived prompt (15 entries) and the released HEAD prompt (30 entries). Across the 15 shared entries, session means tracked closely (Pearson $r=0.98$), but the pooled within-entry SD doubled from 0.43 to 0.87; for example, fastapp on AncientScript spanned 8.5--8.9 in the first session and 4.8--8.3 in the second. Because the prompt changed between sessions without a pinned model snapshot identifier, this variance increase cannot be attributed to the prompt alone. A high ICC therefore coexists with substantial uncertainty in the single call used for publication.

The scorer takes the judge's overall score verbatim. In the archived-prompt sweep, this score differed from the weighted rubric sum by more than 0.5 points in 10 of 45 production-model calls and 25 of 105 calls across all judges. To control for app selection, we crossed 19 apps with five agents and five judges; excluding three unparseable responses left 400 scores on 80 identical agent--app inputs. Three judges ranked fastapp first, while the other two selected qoder and claude (Table~\ref{tab:rq2-judges}). For instance, qwen3.6-plus favored fastapp over qoder by 0.194 points, whereas qwen3.8-flash favored qoder by 0.53 points. Mean pairwise Kendall $\tau$ was 0.48, and across 10,000 paired bootstrap draws, the frequency with which each judge selected its original leader ranged from 38\% to 72\%. These reversals establish sensitivity to judge choice beyond a uniform shift in scoring severity.

% RQ2. Replaces the cross-judge score plot.
% Preamble: \usepackage{booktabs,xcolor,colortbl}
% \setlength{\textfloatsep}{1pt plus 1pt minus 1pt}
% \setlength{\intextsep}{1pt plus 1pt minus 1pt}
\begin{table*}[!htbp]
\vspace{-8px}
\caption{Mean aesthetics scores from five judges viewing identical
frames for each agent on 16 apps. Green and gray mark first and
second place. The gap uses unrounded means. Three different agents
ranked first.}
\label{tab:rq2-judges}
\centering
\begingroup
\definecolor{rqFirst}{RGB}{222,241,224}
\definecolor{rqSecond}{RGB}{235,235,235}
\small
\setlength{\tabcolsep}{4pt}
\ifdim\linewidth<385pt
  \footnotesize
  \setlength{\tabcolsep}{2.5pt}
\fi
\renewcommand{\arraystretch}{1.06}
\begin{tabular*}{\linewidth}{@{\extracolsep{\fill}}lcccccc}
\toprule
 & \multicolumn{5}{c}{\textbf{Mean aesthetics score by agent (0--10)}} & \\
\cmidrule(lr){2-6}
\textbf{Judge} & \textbf{fastapp} & \textbf{claude} & \textbf{codex}
  & \textbf{opencode} & \textbf{qoder} & \textbf{Gap} \\
\midrule
qwen3.6-plus & \cellcolor{rqFirst}\textbf{6.825} & 6.469 & 6.025
  & 6.188 & \cellcolor{rqSecond}6.631 & 0.194 \\
qwen3.7-plus & \cellcolor{rqFirst}\textbf{5.938} & 5.844 & 5.019
  & 5.300 & \cellcolor{rqSecond}5.881 & 0.056 \\
qwen3.8-flash & 5.862 & 5.675 & 5.381
  & \cellcolor{rqSecond}5.988 & \cellcolor{rqFirst}\textbf{6.388} & 0.400 \\
qwen3.8-max & \cellcolor{rqFirst}\textbf{6.612} & 6.000 & 5.781
  & 6.100 & \cellcolor{rqSecond}6.287 & 0.325 \\
deepseek-v4.1-flash-1017 & \cellcolor{rqSecond}6.931
  & \cellcolor{rqFirst}\textbf{7.131} & 5.931 & 6.738 & 6.569 & 0.200 \\
\bottomrule
\end{tabular*}
\endgroup
\vspace{-8px}
\end{table*}

Three judges ranked fastapp first, while the other two selected qoder and claude (Table~\ref{tab:rq2-judges}). For example, qwen3.6-plus favored fastapp over qoder by 0.194 points, whereas qwen3.8-flash favored qoder over fastapp by about 0.53 points. A uniform shift in scoring severity cannot explain this reversal. Mean pairwise Kendall $\tau$ was 0.48. Across 10,000 paired bootstrap draws of the 16 apps, the frequency with which each judge selected its original leader ranged from 38\% to 72\%. The observed differences establish sensitivity to judge choice on these apps, with considerable uncertainty about who would lead on another set.

\begin{table*}[htbp]
\vspace{-8px}
\centering
\caption{Four judges replayed the same 48 assertions. Agreement compares each judge with the archived verdicts. The gap is the pass rate for 23 flagged assertions minus that for 25 pass-matched controls, in percentage points.}
\label{tab:7}
\resizebox{\textwidth}{!}{%
\begin{tabular}{lrrrrrr}
\toprule
Judge & N & Agreement & Pass rate & Referent pass & Control pass & Gap \\
\midrule
qwen3.6-plus (archived) & 48 & 95.8\% & 87.5\% & 87.0\% & 88.0\% & $-$1.0 pp \\
qwen3.8-flash & 48 & 85.4\% & 77.1\% & 87.0\% & 68.0\% & +19.0 pp \\
qwen3.8-max & 48 & 91.7\% & 95.8\% & 95.7\% & 96.0\% & $-$0.3 pp \\
deepseek-v4.1-flash-1017 & 48 & 77.1\% & 72.9\% & 73.9\% & 72.0\% & +1.9 pp \\
\bottomrule
\end{tabular}}
\vspace{-8px}
\end{table*}

\begin{figure}[htbp]
\centering
\includegraphics[width=0.72\columnwidth]{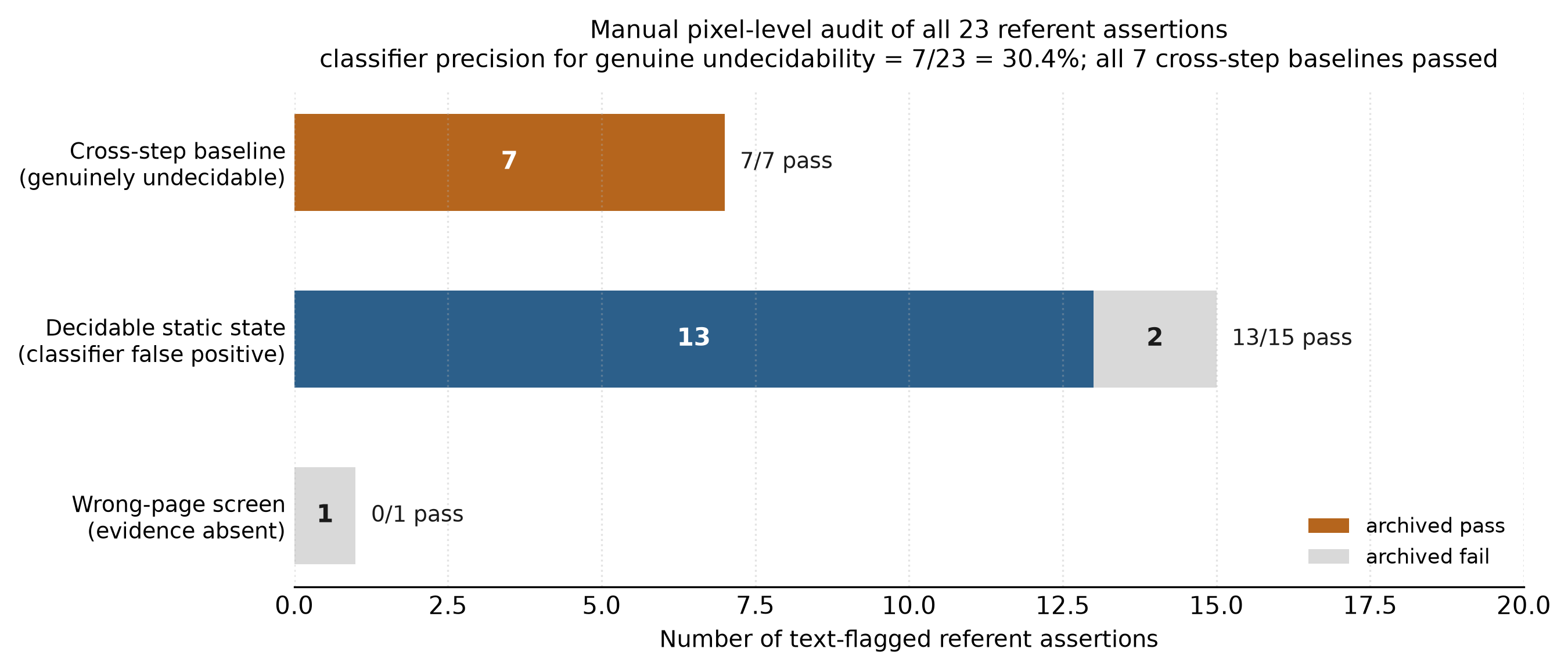}
\caption{Manual review of 23 assertions flagged for references to earlier states. Bars show archived passes and failures. All seven assertions that required evidence missing from the final screenshot passed.}
\label{fig:3}
\vspace{-8px}
\end{figure}

Of 2,017 archived assertions, 1,992 had a saved final screenshot. Replaying the exact prompt at temperature zero on 23 referent assertions and 25 matched controls, the production model reproduced 46 of 48 verdicts (Cohen's $\kappa=0.81$), yet only 34 were unanimous across four models (Fleiss' $\kappa=0.43$). On identical screenshots, the most permissive judge passed 46 assertions and the least permissive passed 35 (Table~\ref{tab:7}). In the full archive, flagged assertions passed more often than unflagged ones (20/23 versus 1,524/1,994). Manual inspection revealed that seven claims required an earlier state absent from the evidence, and the judge passed all seven (Fig.~\ref{fig:3}). These verdicts illustrate how a forced binary decision credits unverified changes. The one-sided exact 95\% lower bound for the pass probability is 65.2\%, and all three exploratory Fisher comparisons yielded Holm-adjusted $p=0.46$ (Section~\ref{sec:threats}).

\rqfinding{Judge Reliability}{Overall, across all controlled re-scoring experiments, VLM judges exhibit instability that materially alters published rankings. While within-model repeats show high intraclass correlation, cross-model evaluations on identical evidence select three distinct top-ranked agents out of five judges, and all seven manually verified undecidable assertions incorrectly pass due to a default-true bias under forced-binary decisions.}

\vspace{-4px}
\subsection{RQ3: Rule sensitivity}
\label{sec:rq3}

\noindent\textbf{Motivation.} A ranking can change when the benchmark rewards a different property or gives more weight to apps with larger test suites RQ3 compares ten scoring rules on the same 34 samples across five agents and checks whether repeated evaluations remain comparable over time.

\noindent\textbf{Results.} Changing the scored dimension changed the winner, while switching from equal weight per app to equal weight per business test preserved all five ranks. Changes in judges and test suites limited longitudinal comparisons. Table~\ref{tab:8} compares the same five agents across rules; only the 19 samples requiring a backend contribute to the backend score.

\begin{table}[htbp]
\centering
\caption{Agent scores under ten rules on 34 paired samples. Bold marks each leader. Macro averages weight samples equally and pooled rates weight tests equally. Aesthetics uses 0--10 and other scores use 0--100.}
\label{tab:8}
\auditTable{5pt}{1.08}
\begin{tabularx}{\linewidth}{l*{5}{Y}}
\toprule
\textbf{Rule} & \textbf{fastapp} & \textbf{claude} & \textbf{codex} & \textbf{opencode} & \textbf{qoder} \\
\midrule
macro success\_rate & \textbf{97.06} & 91.18 & 58.82 & 88.24 & 94.12 \\
\rowcolor{auditBand}
macro business TC & 43.68 & 33.10 & 29.23 & 39.54 & \textbf{47.70} \\
macro quality & \textbf{45.26} & 30.79 & 27.70 & 35.83 & 41.03 \\
\rowcolor{auditBand}
macro experience & 31.76 & 66.41 & 45.18 & 69.38 & \textbf{90.58} \\
macro aesthetics & \phantom{0}\textbf{6.94} & \phantom{0}6.08 & \phantom{0}5.48 & \phantom{0}6.07 & \phantom{0}6.74 \\
\rowcolor{auditBand}
macro stability & 96.94 & 89.81 & 57.45 & 87.87 & \textbf{97.85} \\
macro backend & \textbf{80.90} & \phantom{0}0.41 & \phantom{0}0.00 & \phantom{0}1.26 & \phantom{0}0.00 \\
\midrule[0.3pt]
pooled business TC & 42.19 & 32.64 & 28.61 & 38.51 & \textbf{48.50} \\
\rowcolor{auditBand}
pooled incl.\ launch/skips & 44.46 & 35.12 & 29.89 & 40.75 & \textbf{50.44} \\
\midrule[0.3pt]
equal-weight composite & 60.86 & 61.67 & 42.38 & 62.51 & \textbf{73.27} \\
\bottomrule
\end{tabularx}
\end{table}

Among the five agents, fastapp led on success, quality, aesthetics, and backend, yet ranked last on experience because generation duration receives three times the weight of aesthetics. Conversely, qoder led on business tests and experience but tied codex at zero on backend. Even the close entry-level association between quality and business pass rate (RQ1) did not preserve the leader: qoder led fastapp by 4.02 pp on mean business pass rate, while fastapp led qoder by 4.23 quality points. Pooling business tests widened qoder's lead over fastapp from 4.02 to 6.31 pp. In Table~\ref{tab:10}, paired counts use 34 samples (33 for opencode). In four of ten pairs the median paired difference was zero despite a nonzero pooled gap; for example, fastapp led opencode by 3.68 pp overall, but each won on 14 samples and tied on five. No pair reversed sign.

\begin{table}[htbp]
\centering
\captionsetup{skip=5pt}
% Put both captions in the same row so the two top rules align.
\begin{minipage}[t]{.48\linewidth}
\caption{Business pass rate differences (first minus second agent, pp). W/T/L counts sample wins, ties, and losses for the first agent.}
\label{tab:10}
\end{minipage}\hfill
\begin{minipage}[t]{.48\linewidth}
\caption{Leader stability over 10,000 bootstrap resamples of the 34 paired samples.  Sole top is the fraction of outright wins.  Rank gives the mean rank and 95\% percentile interval.}
\label{tab:11}
\end{minipage}\par
\nointerlineskip
\begin{minipage}[t]{.48\linewidth}
\auditTable[\footnotesize]{4pt}{0.97}
\begin{tabularx}{\linewidth}{Xrrc}
\toprule
\textbf{Pair} & \textbf{Pooled} & \textbf{Median} & \textbf{\auditWTL{W}{T}{L}} \\
\midrule
fastapp--claude & +9.55 & +11.66 & \auditWTL{24}{2}{8} \\
fastapp--codex & +13.58 & +8.05 & \auditWTL{20}{5}{9} \\
fastapp--opencode & +3.68 & 0.00 & \auditWTL{14}{5}{14} \\
fastapp--qoder & $-$6.31 & $-$3.13 & \auditWTL{13}{3}{18} \\
\rowcolor{auditBand}
claude--codex & +4.03 & 0.00 & \auditWTL{12}{9}{13} \\
\rowcolor{auditBand}
claude--opencode & $-$5.87 & $-$3.70 & \auditWTL{6}{9}{18} \\
\rowcolor{auditBand}
claude--qoder & $-$15.86 & $-$11.25 & \auditWTL{7}{4}{23} \\
codex--opencode & $-$9.90 & 0.00 & \auditWTL{7}{11}{15} \\
codex--qoder & $-$19.89 & $-$8.61 & \auditWTL{8}{4}{22} \\
\rowcolor{auditBand}
opencode--qoder & $-$9.99 & 0.00 & \auditWTL{12}{5}{16} \\
\bottomrule
\end{tabularx}
\end{minipage}\hfill
\begin{minipage}[t]{.48\linewidth}
\auditTable[\footnotesize]{5pt}{0.97}
% Match the height of the ten rows at left, keeping the headers level.
\newcommand{\rankStrut}{\rule[-4.85pt]{0pt}{16.167pt}}
\begin{tabularx}{\linewidth}{Xlrr}
\toprule
\textbf{Rule} & \textbf{Leader} & \textbf{Sole top} & \textbf{Rank [95\%]} \\
\midrule
\rankStrut Success & fastapp & 0.491 & 1.52 [1.0, 3.5] \\
\rowcolor{auditBand}
\rankStrut Business & qoder & 0.790 & 1.24 [1.0, 3.0] \\
\rankStrut Experience & qoder & 1.000 & 1.00 [1.0, 1.0] \\
\rowcolor{auditBand}
\rankStrut Backend & fastapp & 1.000 & 1.00 [1.0, 1.0] \\
\rankStrut Pooled TC & qoder & 0.906 & 1.10 [1.0, 2.0] \\
\rowcolor{auditBand}
\rankStrut Composite & qoder & 0.997 & 1.00 [1.0, 1.0] \\
\bottomrule
\end{tabularx}
\end{minipage}
\end{table}

We resampled the 34 samples jointly across agents 10,000 times, assigning average ranks to ties (Table~\ref{tab:11}). Under the success rule, fastapp was the sole leader in only 49.1\% of draws, as its observed lead over qoder corresponds to just one additional success in 34 samples. In contrast, the experience and backend rules consistently selected different leaders across draws.

\begin{figure*}[htbp]
\centering
\includegraphics[width=0.72\textwidth]{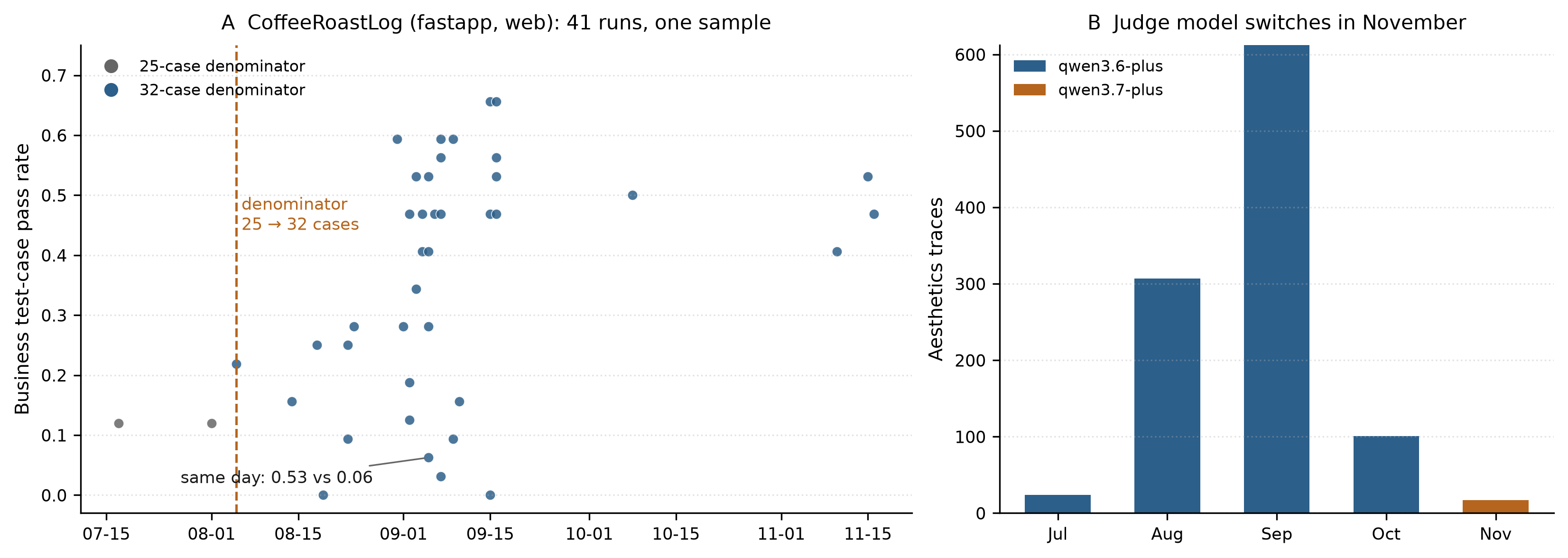}
\caption{Changes in the web evaluation over time. (A) Colors distinguish the 25- and 32-test suites across 41 fastapp runs on CoffeeRoastLog. (B) Monthly counts show the change in aesthetics judge in November.}
\label{fig:5}
\vspace{-4px}
\end{figure*}

Among 170 samples evaluated in multiple workspaces, CoffeeRoastLog illustrates why longitudinal rankings are hard to interpret. Its suite grew from 25 to 32 tests across 41 fastapp runs under unchanged version labels (Fig.~\ref{fig:5}A), yet two September 5 runs scored 0.53 and 0.06. The aesthetics judge also changed in November (Fig.~\ref{fig:5}B). These series cannot isolate agent progress from changes in the instrument, branch, or run.

\rqfinding{Rule Sensitivity}{Overall, across ten aggregation rules applied to identical evidence from five agents, the top-ranked agent reverses depending solely on the chosen scoring dimension, with bootstrap resampling confirming that the success-rate leader holds the sole top rank in only 49.1\% of draws. Furthermore, longitudinal score series conflate agent improvement with unannounced changes in test suites and judge models, rendering temporal ranking comparisons unreliable without explicit instrument version control.}

\vspace{-4px}
\subsection{RQ4: Calibration}
\label{sec:rq4}

\noindent\textbf{Motivation.} RQ4 tests whether removing nonfunctional checks (P2) and separating missing evidence from backend failures (P4) change agent rankings. We compare P4 with production scoring and blanket exclusion of entries without captured requests.

\noindent\textbf{Results.} P2 lowered all five functional pass rates without changing their order. P4 preserved the relative order of four agents and left qoder without enough evidence for a backend rank.

\begin{figure*}[htbp]
\centering
\includegraphics[width=0.72\textwidth]{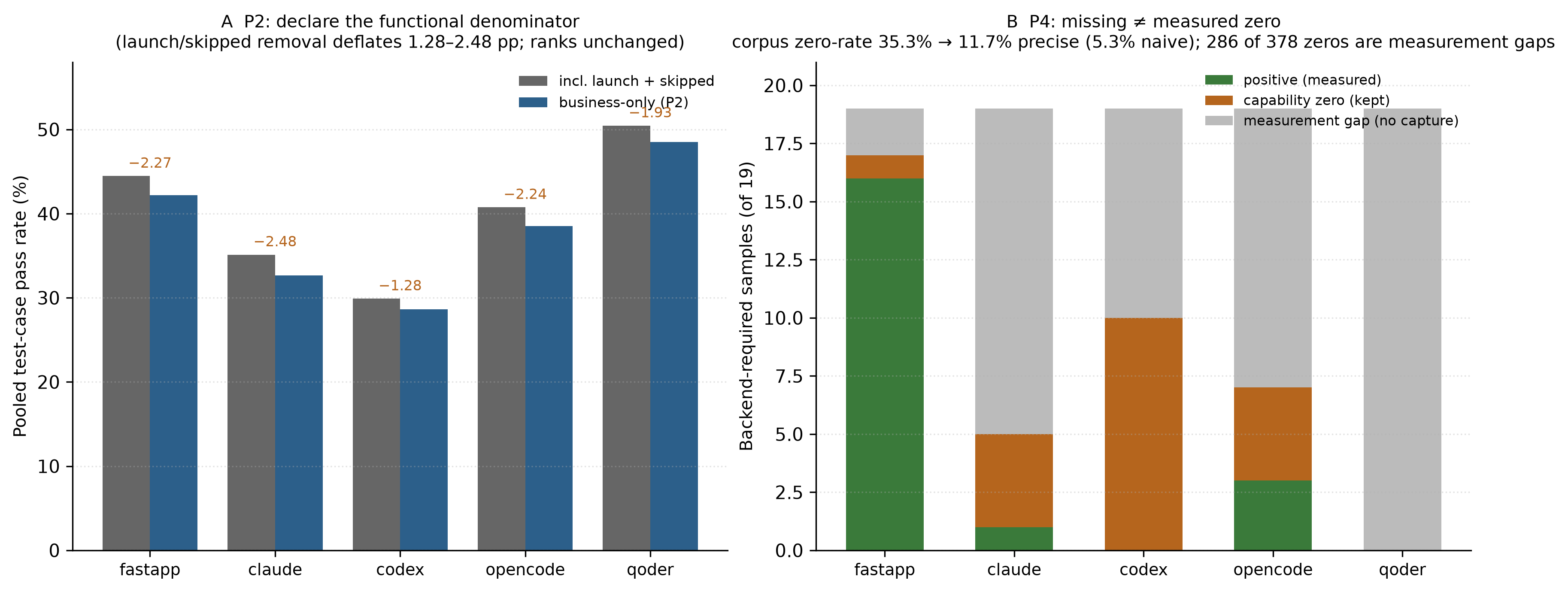}
\caption{Calibration on 34 paired samples. (A) Excluding launch and skipped tests lowered all five pooled rates without changing ranks. (B) The 19 backend entries per agent separate positive scores, retained failures, and missing measurements.}
\label{fig:6}
\vspace{-4px}
\end{figure*}

Under P2, excluding the launch check and skipped cases reduced every agent's pooled pass rate by 1.28--2.48 pp (Table~\ref{tab:8} and Fig.~\ref{fig:6}A). All five retained their ranks. The largest decrease was for claude and the smallest for codex, narrowing the gap between them from 5.23 to 4.03 pp. This contrast estimates the joint effect of exclusions but cannot isolate the contribution of either.

For backend performance, the production rule assigned zero to 378 of 1,070 backend-required entries (35.3\%). Blanket exclusion of 339 zeros without captured requests would leave only 39 zeros among 731 entries (5.3\%), yet 53 of those discarded entries failed during generation or build, explaining the absence of requests. P4 retains these failures and excludes only the 286 verification zeros without captured requests, leaving 92 zeros among 784 entries (11.7\%). Counting 26 ambiguous launch anomalies as failures raises this estimate to 14.6\% (118/810).

The original scores tied codex and qoder at zero, and blanket exclusion would leave both unscored. P4 distinguishes the two outcomes (Fig.~\ref{fig:6}B and Table~\ref{tab:13}). For codex, ten build failures support a score of zero after nine incomplete verifications are excluded. For qoder, all 19 entries lack verification evidence, leaving its score undefined. The other four agents retain their relative order, but their means cover different subsets of 5--17 samples. A complete five-agent backend ranking requires additional evidence.

\begin{table*}[htbp]
\centering
\caption{Backend means after excluding verification zeros without requests (P4) or all entries without requests (naive). Parentheses give retained counts out of 19. A dash indicates that no score can be computed.}
\label{tab:13}
\auditTable{4.6pt}{1.15}
\begin{tabularx}{\linewidth}{Xcccc@{\hspace{1.85em}}c>{\columncolor{auditBand}}cc}
\toprule
\textbf{Agent} & \textbf{Zeros} & \textbf{Build/gen.} & \textbf{With capture} & \textbf{No capture} & \textbf{Original} & \textbf{P4 (n)} & \textbf{Naive (n)} \\
\midrule
fastapp & 3 & 0 & 1 & 2 & 80.90 & \auditMean{90.42}{17} & \auditMean{90.42}{17} \\
claude & 18 & 2 & 2 & 14 & \phantom{0}0.41 & \auditMean{1.54}{5} & \auditMean{2.57}{3} \\
codex & 19 & 10 & 0 & 9 & \phantom{0}0.00 & \auditMean{0.00}{10} & \auditMean{---}{0} \\
opencode & 16 & 3 & 1 & 12 & \phantom{0}1.26 & \auditMean{3.41}{7} & \auditMean{5.97}{4} \\
qoder & 19 & 0 & 0 & 19 & \phantom{0}0.00 & \auditMean{---}{0} & \auditMean{---}{0} \\
\bottomrule
\end{tabularx}
\end{table*}

\rqfinding{Calibration}{Overall, applying the proposed protocol on existing archived evidence corrects functional denominators (P2) and separates missing measurements from measured failures (P4), lowering pooled pass rates by 1.28--2.48 pp without altering agent order. Crucially, P4 resolves ties that blanket exclusion leaves unscored, demonstrating that benchmark validity failures are actionable and correctable without re-running agents.}

% \vspace{-4px}
\section{Discussion}
\label{sec:discussion}

\subsection{Construct, Reliability, and Sensitivity Are Different Mechanisms}
\label{sec:axes}
The three audit axes fail independently and must not be conflated. A dimension can compute the wrong construct even with a perfectly reliable judge: \texttt{success\_rate} is a deterministic gate that does not measure functional correctness. Conversely, high measurement reliability does not guarantee validity or consistency : \texttt{aesthetics} repeats agree closely under the archived prompt (ICC 0.98) but less so under the released HEAD prompt (ICC 0.90), yet the verbatim overall departs from the rubric-weighted sum in 22\% of calls, and agent ordering remains judge-dependent despite only a 0.80 mean-level shift. Furthermore, rankings can be rule-sensitive even when dimensions are valid and judges reliable, because the aggregation unit determines whether pairwise differences appear. These axes also interact: since \texttt{experience} is dominated by generation latency (Section~\ref{sec:rq1}), fastapp leads in quality and aesthetics but ranks last in experience—a reversal driven by a construct gap rather than aggregation alone. Audits must therefore distinguish disclosed design tradeoffs (e.g., weighting latency at 0.75) from undisclosed construct gaps where dimension names advertise unmeasured properties.

For benchmark users, the decision-relevant consequence is concrete. Interpreting a ranking as a capability statement implicitly assumes that dimensions measure their namesakes, judges are stable, and aggregation rules are neutral. Our audit shows all three can fail in production. Because the top-ranked agent reverses across rules (Section~\ref{sec:rq3}), treating an aggregate score as a capability ordering becomes, on this cohort, a decision about the scoring rule rather than the agents. This does not imply the benchmark is uniformly broken—functional signals exist in \texttt{quality}, assertion judges pin temperature to 0, and frames are deduplicated. Rather, specific, correctable gaps between constructs and computations are large enough to alter conclusions. The practical remedy is to report rankings alongside instrument versions, denominators, and judge variance, and to verify rule sensitivity before treating aggregates as capability orderings. While our data do not estimate how often published rankings are affected, they establish that this mechanism exists, is measurable, and is decision-relevant.

\vspace{-6px}
\subsection{The Default-True Gap}
\label{sec:defaulttrue}
The assertion judge passes referent assertions, defined as those whose text contains a cross-step or baseline referent that the final screenshot typically cannot resolve, at a higher rate (87.0\%, 20/23) than the no-detected-referent control class (76.4\%).  We name this the \emph{default-true gap}: when the supplied evidence cannot decide an assertion, the judge tends to answer in favor of the question's intent rather than abstain.  The manual pixel-level audit (Section~\ref{sec:rq2}, Fig.~\ref{fig:3}) sharpens this: only 7 are genuinely undecidable cross-step baselines (marker precision 30.4\%), and all 7 passed, while 15 are decidable static states the marker over-flags and 1 is a wrong-page capture.  The clean signal is therefore the 7/7 pass rate on genuinely undecidable evidence (Fisher one-sided $p=0.153$ versus the control class), not the diluted 20/23 marker rate ($p=0.18$, OR 2.06); the control class remains defined by the absence of detected markers rather than by verified evidence sufficiency.  Both comparisons are directional only at these sample sizes, and we report exact binomial bounds (one-sided 95\% upper bound on the failure rate of the 7/7 class: 34.8\%) rather than significance.  Two design factors amplify the tendency.  First, the assertion oracle is forced-binary in source, requiring the judge to return true or false with no abstain option, so a judge lacking evidence cannot express uncertainty.  Second, referent assertions cluster by agent (9 of the 23 come from fastapp), so agent-level pass-rate differences confound the marker effect.  The gap inflates pass rates exactly on the cases that are least trustworthy, is invisible to aggregate pass-rate reporting, and requires an evidence-sufficiency audit to surface.  It generalizes a single-app observation to 23 assertions across the five-agent cohort and to 58 of 1,696 test-case definitions benchmark-wide.

\vspace{-4px}
\subsection{Reporting Recommendations}
\label{sec:recommendations}
We recommend five practices for app-generation benchmarks, distilled into the calibration protocol of Section~\ref{sec:rule}: publish a construct-to-metric map and name each dimension after what it computes (P1); declare the denominator of every rate and exclude launch checks and skipped cases from functional pass rates (P2); pin judge temperature and seed, or report repeat-measurement variance alongside the score (P3); distinguish a missing measurement from a measured zero, especially for backend capture and white-screen aesthetics (P4); and bind every verdict to the evidence bytes and the instrument version that produced it (P5). These practices are cheap relative to re-running agents: each is a recomputation or a configuration change on existing evidence, and together they make the difference between a reproducible ranking and a plausible one.

\vspace{-4px}
\subsection{Threats to Validity}
\label{sec:threats}

\emph{\textbf{Construct validity.}}
Business tests cover only the behaviors they exercise, and some verdicts depend on the same judge used in our reliability audit. Disagreement with the business pass rate therefore cannot establish an app's true correctness. One annotator reviewed the 23 flagged assertions. We did not verify unflagged cases, so the marker's recall and the prevalence of undecidable assertions remain unknown.

\emph{\textbf{Internal validity.}}
Replaying archived inputs holds generated outputs fixed. However, the aesthetics prompt changed between sessions, and the gateway returned no model snapshot identifier. We therefore estimate repeatability separately by session. Changes in test suites and judges also prevent us from attributing longitudinal score changes to agent improvement alone.

\emph{\textbf{External validity.}}
The study covers one predominantly web-based benchmark. A single agent contributed 1,796 of 2,072 samples. Pairing improves comparability within the selected tasks, but the observed rankings and failure rates may differ across platforms, agents, and benchmarks.

\emph{\textbf{Conclusion validity.}}
Bootstrap estimates describe sensitivity to resampling the 34 paired tasks or the 16 apps shared across judges. With only seven undecidable cases and uneven representation across agents, the assertion comparisons remain exploratory. All three Holm-adjusted $p$-values were 0.46. Backend estimates also depend on how we classify ambiguous failures. Counting 26 launch anomalies as failures instead of missing measurements raises the calibrated zero rate from 11.7\% to 14.6\%.

\vspace{-4px}
\section{Conclusion}
\label{sec:conclusion}
In this work, we introduced \BenchAudit{}, a validity-audit protocol that mitigates the unchecked assumptions behind app-generation benchmark rankings by treating the scoring pipeline as the object of study.  \BenchAudit{} reconstructs every scoring formula from source, audits construct alignment over the full production corpus with declared denominators, measures judge reliability by controlled re-scoring under byte-exact prompts, and recomputes rankings under ten aggregation rules, distilling the findings into a five-rule calibration protocol.  Our instantiation on 2,120 platform entries from 172 workspaces over seven months shows that the success-rate dimension is identically a generation-and-launch gate (2,119/2,119) whose 98.6\% false-success rate exposes a construct mismatch; that the aesthetics judge is repeat-reliable yet judge-dependent, with three distinct leaders across five judges on identical apps and a verbatim overall that departs from its rubric in 22\% of calls; that all seven genuinely undecidable assertions passed, a default-true gap; and that the top-ranked agent reverses across scoring rules, robustly under bootstrap resampling.  These are not implementation bugs but gaps between construct, computation, and aggregation.  The calibration shows they are correctable on existing evidence without re-running agents.  The next step is a prospective study that applies the calibration protocol before scoring, with an independent holdout suite and pinned judges, to measure how much of the observed ranking instability removes.

\vspace{-4px}
\section{Data Availability}
We provide an anonymized replication package that includes 2,120 evaluation records from 172 workspaces and 2,017 archived assertions. It includes scores for five agents on the same 34 tasks, repeated aesthetics ratings, and verdicts from four judges on 48 matched assertions. We also provide manual assessments of all 23 flagged assertions, the judge prompt templates, and the SHA-256 digests logged for each prompt. The supplied Python scripts reproduce the numerical results in all eight tables offline, including scores under ten aggregation rules and bootstrap confidence intervals for agent ranks. To protect anonymity, we omit the generated apps, screenshots, raw model responses, and private logs. Repeating the visual evaluations requires the original screenshots and access to the judge models. The data and analysis code are available at \url{https://anonymous.4open.science/r/BenchAudit-DC70/}. 

% \input{sections/methodology}

% \input{sections/experiment_setting}

% \input{sections/results}

% \input{sections/discussion}

% \input{sections/conclusion}
%% ---------------------------------------------------------------------------

\balance
\bibliographystyle{ACM-Reference-Format}
\bibliography{refs}

\end{document}